\documentclass{amia}
\usepackage{amsmath,amssymb}
\usepackage{booktabs}
\usepackage{enumitem}
\usepackage{hyperref}
\begin{document}

\title{Fair-LoRA: A Unified LoRA Framework for Fairness-Aware Medical Vision-Language Model Fine-Tuning}

\author{Zijian Gu, MS$^1$, Yuxi Liu, PhD$^2$, Zhenhao Zhang, MS$^3$, Peng Wang, MS$^4$, Qianhong Zhao, PhD$^4$, Song Wang, PhD$^5$, Jiang Bian, PhD$^2$}

\institutes{
    $^1$University of Rochester, Rochester, NY;
    $^2$Indiana University School of Medicine, Indianapolis, IN;
    $^3$University of Adelaide, Adelaide, Australia;
    $^4$University of Virginia, Charlottesville, VA;
    $^5$University of Central Florida, Orlando, FL
}

\maketitle

\section*{Abstract}

\textit{Vision-language models (VLMs) show strong promise for medical diagnosis, yet fine-tuning on demographically imbalanced clinical datasets can amplify performance disparities across patient subgroups. Moreover, many existing fairness interventions rely on full-model fine-tuning, which is often impractical for billion-parameter foundation models. We propose \textbf{Fair-LoRA}, a unified framework that incorporates multiple fairness objectives through Low-Rank Adaptation (LoRA), including group-aware reweighting (\textbf{GroupDRO-LoRA}), fairness regularization (\textbf{FR-LoRA}), and a hybrid strategy that combines both (\textbf{HF-LoRA}). Building on our preliminary work, we use soft accuracy, a differentiable approximation of subgroup accuracy, to enable gradient-based optimization of fairness regularizers based on subgroup accuracy gaps. Experiments on glaucoma detection across ethnicity groups and cardiomegaly detection across race groups show that \textbf{Fair-LoRA} reduces subgroup accuracy gaps while updating less than 0.5\% of model parameters. These results suggest that parameter efficiency and fairness are compatible, supporting the practical deployment of fair medical AI systems in resource-constrained clinical settings.}

\section*{Introduction}

Vision-language models (VLMs) are increasingly adopted in medical imaging, enabling tasks from diagnostic classification to automated report generation \cite{moor2023foundation, sun2025visual, xin2025med3dvlm, chang2025image, kurz2025benchmarking, dutta2025vision}. In real-world applications, deploying these models in clinical workflows typically requires supervised fine-tuning on task-specific datasets after large-scale image--text pre-training. However, this fine-tuning stage can introduce or amplify demographic bias, i.e., systematic performance disparities across patient subgroups defined by protected attributes such as race/ethnicity and sex \cite{rajkomar2018ensuring, liu2025natural, liu2025gatorclr}. Empirically, such disparities have been observed in healthcare machine learning systems and risk reinforcing existing health inequities \cite{rajkomar2018ensuring, obermeyer2019dissecting, seyyed2021underdiagnosis}. A key driver is severe demographic imbalance in real-world data. Under such imbalance, standard empirical risk minimization that optimizes average accuracy can yield strong aggregate performance while degrading performance for underrepresented subgroups, resulting in poorer generalization to minority populations \cite{mazurowski2008training, sagawa2020distributionally, larrazabal2020gender, mosquera2024class}. 

Recent studies have systematically evaluated fairness in vision--language learning and benchmarked demographic bias across medical imaging foundation models, reporting persistent performance disparities across architectures and clinical domains \cite{luo2024fairclip, jin2024fairmedfm}. These results suggest that fairness failures are not confined to a particular dataset or model design but can recur during domain adaptation and fine-tuning. Although prior work on fair machine learning offers formal objectives and algorithmic interventions to reduce subgroup disparities, directly applying these methods to billion-parameter VLMs is often infeasible. Classical approaches, including group reweighting \cite{sagawa2020distributionally} and fairness regularization \cite{kamishima2012fairness}, typically require full-model fine-tuning and repeated optimization, resulting in substantial computational and memory overhead at the foundation-model scale. Parameter-efficient fine-tuning (PEFT) provides a scalable alternative: methods such as Low-Rank Adaptation (LoRA) update only a small number of trainable parameters while keeping the backbone frozen \cite{hu2022lora}. Although recent studies have begun to explore PEFT for fairness-based adaptation in medical imaging \cite{dutt2024fairtune}, existing solutions remain largely objective-specific and lack a unified framework that can accommodate diverse fairness criteria and directly optimize subgroup performance gaps.

In this paper, we propose \textbf{Fair-LoRA}, a unified LoRA-based framework for fairness-aware fine-tuning of medical VLMs. \textbf{Fair-LoRA} is designed to reduce subgroup performance disparities under demographic imbalance while remaining scalable to billion-parameter VLMs through parameter-efficient updates. Specifically, we keep the backbone frozen and optimize lightweight LoRA adapters, updating only a small fraction of parameters (less than 0.5\%). Under a shared LoRA parameterization, \textbf{Fair-LoRA} incorporates three complementary fairness strategies within a single parameter-efficient training paradigm, including (i)~\textbf{GroupDRO-LoRA}, which adapts distributionally robust optimization\cite{sagawa2020distributionally} via dynamic group reweighting; (ii)~\textbf{FR-LoRA}, which introduces a differentiable fairness regularizer that explicitly penalizes subgroup accuracy gaps through soft accuracy; and (iii)~\textbf{HF-LoRA}, a hybrid objective that combines reweighting and regularization to balance overall performance and equity. This work extends our preliminary study on glaucoma diagnosis,\cite{gu2025fairness} which explored fairness-regularized and inverse-frequency-reweighted LoRA on a different base VLM (Qwen2.5-VL-7B) and reported only MaxAccGap. Here we add GroupDRO-LoRA, use square-root instead of linear inverse-frequency weights in the hybrid objective (HF-LoRA, the counterpart of Hybrid-LoRA in our preliminary study), switch to InternVL2.5-8B, add CheXpert Plus, and report four fairness metrics; results are therefore not directly comparable across the two studies.

Our contributions are fourfold: (i) we introduce \textbf{Fair-LoRA}, a unified and scalable PEFT framework that incorporates multiple fairness objectives for medical VLM fine-tuning via LoRA while updating less than 0.5\% of model parameters; (ii) we build on the differentiable soft accuracy approximation from our preliminary study\cite{gu2025fairness} to enable gradient-based optimization of subgroup-gap metrics; (iii) we develop three fairness-aware optimization strategies, \textbf{GroupDRO-LoRA}, \textbf{FR-LoRA}, and \textbf{HF-LoRA}, under the same LoRA parameterization, enabling comparisons across objectives; and (iv) we conduct extensive experiments on two demographically imbalanced medical imaging benchmarks, demonstrating that fairness improvements can be achieved without full-model fine-tuning.

\section*{Method}
\begin{figure}[H]
  \centering
  \includegraphics[width=1.0\textwidth]{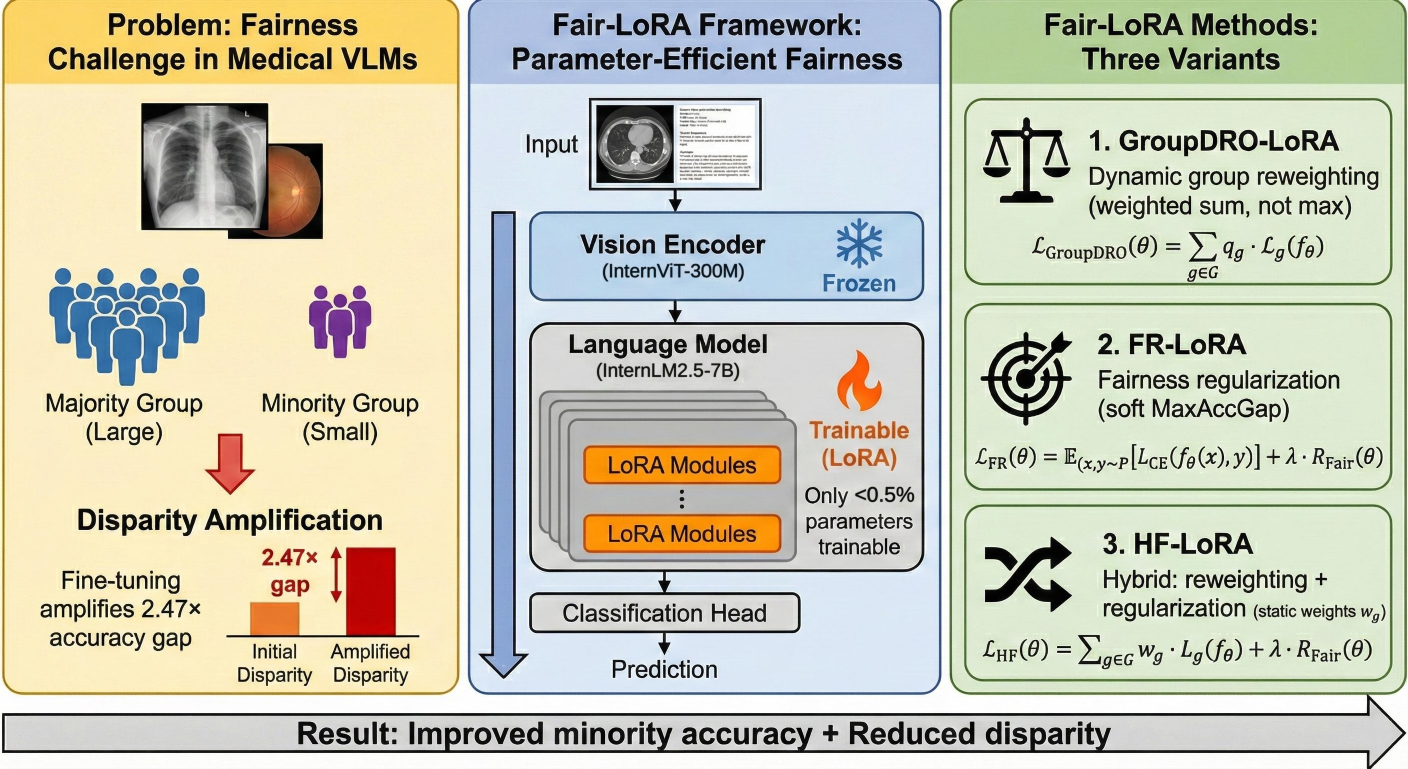}
  \caption{Overview of the proposed \textbf{Fair-LoRA} framework. \textbf{Left}: Under demographic imbalance, standard fine-tuning (e.g., ERM/vanilla LoRA) can amplify subgroup disparities, increasing the accuracy gap by $2.47\times$. \textbf{Center}: Fair-LoRA performs parameter-efficient, fairness-aware adaptation by freezing the vision encoder and training lightweight LoRA adapters on the language-model side, updating less than $0.5\%$ of model parameters. \textbf{Right}: Under a unified LoRA parameterization, Fair-LoRA provides three fairness-aware variants: GroupDRO-LoRA (dynamic group reweighting for worst-group robustness), FR-LoRA (fairness regularization via a differentiable soft accuracy), and HF-LoRA (hybrid inverse-frequency reweighting plus fairness regularization to balance the accuracy--fairness trade-off).} 
  \label{fig:framework}
\end{figure}

In this study, we present \textbf{Fair-LoRA}, a unified LoRA-based framework for fairness-aware fine-tuning of medical VLMs. All variants share the same LoRA parameterization, enabling comparisons across fairness objectives while retaining the computational efficiency of PEFT. Figure~\ref{fig:framework} provides an overview of the \textbf{Fair-LoRA} framework.

\textbf{Problem Formulation.} We study fairness-aware medical image classification under demographic imbalance. Let $\mathcal{D} = \{(x_i, y_i, s_i)\}_{i=1}^{N}$ denote a medical dataset, where $x_i$ is a medical image together with its accompanying clinical text, $y_i \in \{0, 1\}$ is the diagnostic label, and $s_i \in \mathcal{G} = \{g_1, \ldots, g_K\}$ is a sensitive demographic attribute (e.g., sex, race/ethnicity, or age group) that partitions the population into $K$ subgroups. We quantify fairness using four standard group-based criteria, Maximum Accuracy Gap (MaxAccGap), Demographic Parity Gap ($\Delta$DP), Equal Opportunity Gap ($\Delta$EO), and Equalized Odds Difference ($\Delta$EOD), where smaller values indicate improved fairness (see Evaluation Metrics).

\textbf{LoRA Architecture.} We adopt Low-Rank Adaptation (LoRA) \cite{hu2022lora} in a parameter-efficient manner by applying it only to the language model component, specifically to the attention projection layers (\texttt{wqkv}, \texttt{wo}), while keeping the vision encoder fully frozen. For a pre-trained weight matrix $W_0 \in \mathbb{R}^{d \times k}$, LoRA introduces two low-rank matrices $A \in \mathbb{R}^{r \times k}$ and $B \in \mathbb{R}^{d \times r}$ as follows:
\begin{equation}
W = W_0 + \frac{\alpha}{r} BA.
\end{equation}
With rank $r=64$ and scaling $\alpha=128$, LoRA adds about 37.7M trainable parameters, 0.49\% of the language model's parameters. A classification head on the language model output produces the diagnostic prediction.

\textbf{GroupDRO-LoRA} targets the worst-group loss by dynamically reweighting group-wise losses as follows:
\begin{equation}
\mathcal{L}_{\text{GroupDRO}} = \sum_{g \in \mathcal{G}} q_g^{(t)} \cdot \mathcal{L}_{\text{CE}}^{(g)}, \quad q_g^{(t+1)} = \frac{q_g^{(t)} \cdot \exp(\eta \cdot \ell_g^{(t)})}{\sum_{g'} q_{g'}^{(t)} \cdot \exp(\eta \cdot \ell_{g'}^{(t)})}
\end{equation}
where $\mathcal{L}_{\text{CE}}^{(g)}$ denotes the cross-entropy loss for group $g$, $\ell_g^{(t)}$ is its value at iteration $t$, and $\eta = 0.001$ is the update step size.

Following our preliminary study,\cite{gu2025fairness} \textbf{FR-LoRA} explicitly penalizes subgroup performance disparities through a differentiable fairness regularizer as follows:
\begin{equation}
\mathcal{L}_{\text{FR}} = \mathcal{L}_{\text{CE}} + \lambda \cdot \text{MaxAccGap}_{\text{soft}},
\end{equation}
where $\text{MaxAccGap}_{\text{soft}} = \max_g \text{SoftAcc}_g - \min_g \text{SoftAcc}_g$ is a smooth surrogate of MaxAccGap. Here, $\text{SoftAcc}_g = \frac{1}{|\mathcal{B}_g|} \sum_{i \in \mathcal{B}_g} p_\theta(y_i \mid x_i)$ replaces hard correctness indicators with prediction probabilities, enabling gradient-based optimization, where $\mathcal{B}_g$ is the set of group-$g$ samples in the current mini-batch.

\textbf{HF-LoRA} combines group reweighting with the fairness regularizer as follows:
\begin{equation}
\mathcal{L}_{\text{HF}} = \sum_{g \in \mathcal{G}} w_g \cdot \mathcal{L}_{\text{CE}}^{(g)} + \lambda \cdot \text{MaxAccGap}_{\text{soft}}, \quad w_g = \min\left(\sqrt{\frac{N}{n_g}},\; w_{\max}\right)
\end{equation}
where $n_g$ is the number of training samples in group $g$, $w_g$ is an inverse-frequency weight with square-root scaling to mitigate extreme values, and we set $w_{\max}=10$.

\section*{Experimental Setup}
\textbf{Datasets.} We evaluate on two publicly available benchmarks with demographic imbalance. 
(i) \textit{Harvard-FairVLMed} \cite{luo2024fairclip}: 10,000 SLO fundus images, each paired with a GPT-4-summarized clinical note, for glaucoma detection, using ethnicity as the sensitive attribute (training split: Non-Hispanic 90.6\%, Unknown 5.4\%, Hispanic 4.0\%; train/val/test splits are: 7,000/1,000/2,000). 
(ii) \textit{CheXpert Plus} \cite{chambon2024chexpert}: chest X-rays paired with the impression section of the radiology report, for cardiomegaly detection, using race as the sensitive attribute (training split: White 53.9\%, Other 26.6\%, Asian 10.7\%, Black 8.8\%; train/val/test splits: 5,065/723/1,449).

\textbf{Implementation Details.} We use InternVL2.5-8B\cite{chen2024internvl} as the base VLM. LoRA is applied to the language model attention layers with rank $r=64$, scaling $\alpha=128$, and dropout 0.05. All methods are trained for 1 epoch using AdamW (i.e., learning rate $1 \times 10^{-5}$ using a cosine learning-rate schedule). For \textbf{Fair-LoRA} variants, we set $\lambda = 0.5$ for \textbf{HF-LoRA} and $\eta = 0.001$ for \textbf{GroupDRO-LoRA}. For \textbf{FR-LoRA}, we use $\lambda = 0.1$ on Harvard-FairVLMed and $\lambda = 0.5$ on CheXpert Plus.

\textbf{Baselines.} We compare against Zero-shot (i.e., pre-trained VLM without fine-tuning) and Vanilla LoRA (i.e., standard LoRA with cross-entropy loss only).

\textbf{Evaluation Metrics.} We report overall accuracy (Acc) and four group-based fairness metrics, where lower values suggest smaller subgroup disparities. Let $\text{Acc}_g$, $\text{TPR}_g$, and $\text{FPR}_g$ denote the accuracy, true positive rate, and false positive rate of subgroup $g$, respectively.
\begin{itemize}[nosep,leftmargin=*]
    \item \textit{Maximum Accuracy Gap}: $\text{MaxAccGap} = \max_g \text{Acc}_g - \min_g \text{Acc}_g$.
    \item \textit{Demographic Parity Gap}: $\Delta\text{DP} = \max_g P(\hat{Y}{=}1 \mid S{=}g) - \min_g P(\hat{Y}{=}1 \mid S{=}g)$.
    \item \textit{Equal Opportunity Gap}\cite{hardt2016equality}: $\Delta\text{EO} = \max_g \text{TPR}_g - \min_g \text{TPR}_g$.
    \item \textit{Equalized Odds Difference}: $\Delta\text{EOD} = \frac{1}{2}\big[(\max_g \text{TPR}_g - \min_g \text{TPR}_g) + (\max_g \text{FPR}_g - \min_g \text{FPR}_g)\big]$.
\end{itemize}

\section*{Results}
\textbf{Fairness-Aware Fine-Tuning Under Demographic Imbalance (Glaucoma/Ethnicity and Cardiomegaly/Race).} 
Tables~\ref{tab:results} and~\ref{tab:chexpert_results} report test-set performance on Harvard-FairVLMed (glaucoma; ethnicity; 2,000 samples) and CheXpert Plus (cardiomegaly; race; 1,449 samples). On Harvard-FairVLMed, three findings emerge (Tables~\ref{tab:results}--\ref{tab:pergroup}). First, standard fine-tuning can worsen subgroup disparities. Compared with zero-shot, Vanilla LoRA boosts overall accuracy by 10.85 points (57.30\%$\rightarrow$68.15\%) but increases MaxAccGap from 7.65\% to 18.89\% (2.47$\times$), leaving Hispanic accuracy unchanged at 50.00\% despite gains for the Non-Hispanic and Unknown groups (as shown in Table~\ref{tab:pergroup}). Second, fairness-aware objectives reduce subgroup accuracy gaps. \textbf{GroupDRO-LoRA} yields the smallest MaxAccGap among fine-tuned methods (11.70\%) and the best $\Delta$EOD, while \textbf{HF-LoRA} provides the strongest accuracy--fairness trade-off (68.15\% accuracy with 13.51\% MaxAccGap). Third, the fairness gains come with minimal accuracy cost. \textbf{HF-LoRA} matches Vanilla LoRA in overall accuracy yet reduces MaxAccGap by 5.38 points and improves Hispanic accuracy by 5.26 points.

On CheXpert Plus, Vanilla LoRA substantially improves accuracy over zero-shot but shows a notable equalized-odds disparity (higher $\Delta$EOD), motivating explicit fairness constraints, as shown in Table~\ref{tab:chexpert_results}. \textbf{FR-LoRA} achieves the highest accuracy (83.02\%) while reducing MaxAccGap, $\Delta$DP, and $\Delta$EOD relative to Vanilla LoRA. In contrast, \textbf{HF-LoRA} achieves the best equalized-odds performance among fine-tuned methods ($\Delta$EOD = 12.48\%) and the lowest $\Delta$EO, while improving Black accuracy by 4.72 points over Vanilla LoRA, as shown in Table~\ref{tab:chexpert_pergroup}. Finally, \textbf{GroupDRO-LoRA} underperforms on CheXpert Plus despite its strong performance on glaucoma, suggesting that the optimal fairness objective is dataset-dependent.

\begin{table}[H]
  \centering
  \caption{Harvard-FairVLMed glaucoma detection (ethnicity) test-set performance (n=2,000). \emph{Acc} denotes overall accuracy ($\uparrow$ higher is better). \emph{MaxAccGap}, $\Delta$DP, $\Delta$EO, and $\Delta$EOD quantify subgroup disparities ($\downarrow$ lower is fairer). Bold indicates the best result among fine-tuned methods.}
  \label{tab:results}
  \begin{tabular}{lccccc}
    \toprule
    \textbf{Method} & \textbf{Acc} & \textbf{MaxAccGap}$\downarrow$ & \textbf{$\Delta$DP}$\downarrow$ & \textbf{$\Delta$EO}$\downarrow$ & \textbf{$\Delta$EOD}$\downarrow$ \\
    \midrule
    Zero-shot & 57.30 & 7.65 & 13.81 & 24.07 & 13.98 \\
    Vanilla LoRA & \textbf{68.15} & 18.89 & \textbf{5.36} & 21.36 & 17.81 \\
    GroupDRO-LoRA & 66.50 & \textbf{11.70} & 5.75 & \textbf{15.20} & \textbf{10.16} \\
    FR-LoRA & 67.55 & 16.91 & 6.82 & 19.56 & 15.72 \\
    HF-LoRA & \textbf{68.15} & 13.51 & 8.50 & 20.70 & 12.91 \\
    \bottomrule
  \end{tabular}
\end{table}

\begin{table}[H]
  \centering
  \caption{Harvard-FairVLMed per-ethnicity accuracy (\%) for glaucoma detection on the test set (n=2,000). The Hispanic subgroup accounts for 3.8\% of the test set (n=76). Bold indicates the best result among fine-tuned methods.}
  \label{tab:pergroup}
  \begin{tabular}{lccc}
    \toprule
    \textbf{Method} & \textbf{Hispanic} & \textbf{Non-Hispanic} & \textbf{Unknown} \\
    \midrule
    Zero-shot & 50.00 & 57.65 & 56.48 \\
    Vanilla LoRA & 50.00 & \textbf{68.89} & \textbf{68.52} \\
    GroupDRO-LoRA & \textbf{55.26} & 66.96 & 66.67 \\
    FR-LoRA & 51.32 & 68.23 & 67.59 \\
    HF-LoRA & \textbf{55.26} & 68.78 & 66.67 \\
    \bottomrule
  \end{tabular}
\end{table}

\begin{table}[H]
  \centering
  \caption{CheXpert Plus cardiomegaly detection (race) test-set performance (n=1,449). \emph{Acc} denotes overall accuracy ($\uparrow$). Disparity metrics \emph{MaxAccGap}, $\Delta$DP, $\Delta$EO, and $\Delta$EOD are reported with $\downarrow$ indicating lower is fairer. Bold indicates the best result among fine-tuned methods.}
  \label{tab:chexpert_results}
  \begin{tabular}{lccccc}
    \toprule
    \textbf{Method} & \textbf{Acc} & \textbf{MaxAccGap}$\downarrow$ & \textbf{$\Delta$DP}$\downarrow$ & \textbf{$\Delta$EO}$\downarrow$ & \textbf{$\Delta$EOD}$\downarrow$ \\
    \midrule
    Zero-shot & 53.28 & 12.21 & 6.62 & 9.55 & 11.02 \\
    Vanilla LoRA & 82.47 & 11.80 & 11.16 & 8.59 & 20.43 \\
    GroupDRO-LoRA & 82.26 & 12.59 & 9.64 & 10.52 & 20.28 \\
    FR-LoRA & \textbf{83.02} & \textbf{10.28} & \textbf{7.30} & 8.60 & 16.09 \\
    HF-LoRA & 81.02 & 10.41 & 8.02 & \textbf{6.02} & \textbf{12.48} \\
    \bottomrule
  \end{tabular}
\end{table}

\begin{table}[H]
  \centering
  \caption{CheXpert Plus per-race accuracy (\%) for cardiomegaly detection on the test set (n=1,449). The Black subgroup accounts for 8.8\% of the test set (n=127). Bold indicates the best result among fine-tuned methods.}
  \label{tab:chexpert_pergroup}
  \begin{tabular}{lcccc}
    \toprule
    \textbf{Method} & \textbf{White} & \textbf{Asian} & \textbf{Black} & \textbf{Other} \\
    \midrule
    Zero-shot & 54.24 & 54.73 & 42.52 & 54.29 \\
    Vanilla LoRA & 80.07 & 90.54 & 78.74 & \textbf{85.87} \\
    GroupDRO-LoRA & 80.07 & 90.54 & 77.95 & 85.32 \\
    FR-LoRA & \textbf{80.93} & \textbf{91.22} & 81.10 & 85.04 \\
    HF-LoRA & 78.11 & 88.51 & \textbf{83.46} & 83.66 \\
    \bottomrule
  \end{tabular}
\end{table}

\textbf{Hyperparameter sensitivity analysis.} 
We study the sensitivity of HF-LoRA to two key hyperparameters: (i) the fairness-regularization weight $\lambda$ (0.1/0.5/1.0) and (ii) the inverse-frequency reweighting scheme (square-root versus linear scaling). Table~\ref{tab:ablation} summarizes the results on the Harvard-FairVLMed glaucoma detection benchmark. Relative to the default setting ($\lambda{=}0.5$ with square-root scaling), overly strong regularization ($\lambda{=}1.0$) degrades both accuracy and fairness, increasing all disparity metrics. Moreover, square-root scaling outperforms linear scaling, yielding lower subgroup gaps across the fairness measures used.

\begin{table}[H]
  \centering
  \caption{Hyperparameter sensitivity analysis of HF-LoRA on the Harvard-FairVLMed glaucoma test set.}
  \label{tab:ablation}
  \begin{tabular}{lccccc}
    \toprule
    \textbf{Configuration} & \textbf{Acc} & \textbf{MaxAccGap}$\downarrow$ & \textbf{$\Delta$DP}$\downarrow$ & \textbf{$\Delta$EO}$\downarrow$ & \textbf{$\Delta$EOD}$\downarrow$ \\
    \midrule
    $\lambda$=0.5, sqrt & 68.15 & \textbf{13.51} & \textbf{8.50} & \textbf{20.70} & \textbf{12.91} \\
    $\lambda$=0.1, sqrt & \textbf{68.25} & 13.62 & 9.94 & 22.20 & 13.10 \\
    $\lambda$=1.0, sqrt & 67.50 & 19.65 & 9.21 & 28.39 & 20.17 \\
    $\lambda$=0.5, linear & 67.95 & 16.15 & 9.24 & 24.81 & 16.13 \\
    \bottomrule
  \end{tabular}
\end{table}

\begin{figure}[H]
  \centering
  \includegraphics[width=0.85\textwidth]{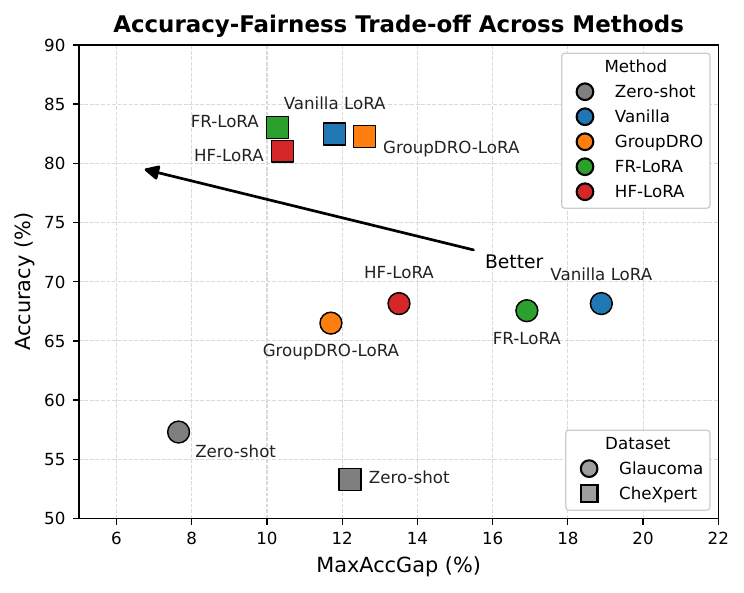}
  \caption{Accuracy--fairness trade-off across methods and datasets. Overall accuracy ($\uparrow$) is plotted against MaxAccGap ($\downarrow$; lower indicates smaller subgroup disparity). Circles denote Harvard-FairVLMed glaucoma detection (ethnicity), and squares denote CheXpert Plus cardiomegaly detection (race). Points closer to the upper-left indicate a more favorable accuracy--fairness balance.}
  \label{fig:pareto}
\end{figure}

\textbf{Accuracy--Fairness Trade-off.}
Figure~\ref{fig:pareto} visualizes the trade-off between overall accuracy (higher is better) and subgroup disparity measured by MaxAccGap (lower is fairer), where points closer to the upper-left indicate a more favorable accuracy--fairness balance. On Harvard-FairVLMed, Vanilla LoRA improves accuracy but substantially increases MaxAccGap, whereas fairness-aware variants shift the operating point leftward, reducing disparities; in particular, \textbf{GroupDRO-LoRA} achieves the lowest MaxAccGap among fine-tuned methods while \textbf{HF-LoRA} preserves Vanilla-level accuracy with a smaller gap. On CheXpert Plus, \textbf{FR-LoRA} achieves the highest accuracy and yields the lowest MaxAccGap, highlighting that the optimal fairness objective can be dataset-dependent.

\begin{figure}[H]
  \centering
  \includegraphics[width=1.0\textwidth]{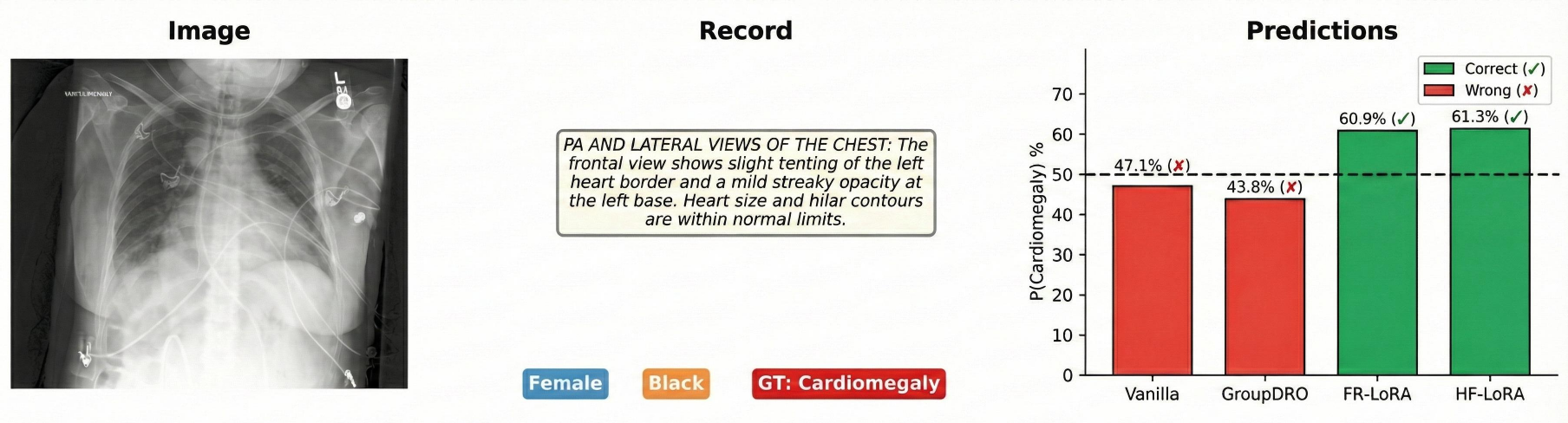}
  \caption{Case study: cardiomegaly prediction for a Black female patient. With a 50\% decision threshold, Vanilla LoRA and GroupDRO-LoRA predict below the threshold ($\times$), whereas FR-LoRA and HF-LoRA correctly identify cardiomegaly ($\checkmark$).}
  \label{fig:case_study}
\end{figure}

\textbf{Case Study: Individual Patient Analysis.} Figure~\ref{fig:case_study} shows a representative CheXpert Plus test case to illustrate the practical impact of the \textbf{Fair-LoRA} framework at the individual level. The patient is a Black female with ground-truth cardiomegaly. Using a 50\% decision threshold, Vanilla LoRA and \textbf{GroupDRO-LoRA} assign probabilities below the threshold (47.1\% and 43.8\%), leading to incorrect negative predictions. In contrast, \textbf{FR-LoRA} and \textbf{HF-LoRA} correctly predict cardiomegaly with probabilities above 50\% (60.9\% and 61.3\%). This result suggests that fairness-aware regularization can recover clinically relevant signals for underrepresented patients that standard fine-tuning may fail to capture.

\section*{Discussion}

\textbf{Why Standard Fine-tuning Can Worsen Disparities.} 
Under severe demographic imbalance, standard LoRA fine-tuning is dominated by majority-group gradients, so optimization primarily reduces majority risk. As a result, average accuracy can improve substantially (57.30\%$\rightarrow$68.15\%) while minority performance fails to improve (Hispanic remains at 50.00\%), yielding a much larger subgroup gap (MaxAccGap 7.65\%$\rightarrow$18.89\%, 2.47$\times$) (Tables~\ref{tab:results}--\ref{tab:pergroup}). This result suggests that vanilla fine-tuning disproportionately fits majority-associated representations rather than learning features that transfer across demographic strata.

\textbf{Why Hybrid Fairness Helps.} 
\textbf{HF-LoRA} couples two complementary signals: (i) inverse-frequency group reweighting with sqrt scaling to increase the effective contribution of underrepresented groups during optimization, and (ii) an explicit disparity penalty via MaxAccGap regularization to directly discourage large subgroup performance gaps. Together, these components preserve overall accuracy (68.15\%, matching Vanilla LoRA) while improving minority outcomes (Hispanic 55.26\%) and substantially reducing disparity (MaxAccGap 13.51\% vs.\ 18.89\%) (Tables~\ref{tab:results}--\ref{tab:pergroup}). This hybrid objective targets both the optimization imbalance (who drives the gradients) and the evaluation disparity (how far groups drift apart).

\textbf{Clinical Relevance and Remaining Gaps.} 
The 5.26-point improvement for Hispanic patients corresponds to 4 additional correct diagnoses among 76 Hispanic test cases, illustrating a tangible benefit at the point of care (Table~\ref{tab:pergroup}). On CheXpert Plus, HF-LoRA increases Black patient accuracy from 78.74\% to 83.46\% (Table~\ref{tab:chexpert_pergroup}), indicating improved reliability for an underrepresented subgroup. Nevertheless, nontrivial subgroup gaps persist, highlighting that fairness-aware fine-tuning mitigates but does not eliminate bias under extreme imbalance.

\textbf{Limitations.} 
Our evidence is based on two datasets and a single base VLM, so broader generalization across diseases, imaging modalities, and sensitive attributes (beyond ethnicity/race) remains to be validated. In addition, small minority subgroup sizes (approximately 4\% Hispanic and 9\% Black in the test sets) limit statistical power and can inflate variance in subgroup metrics, motivating future studies with larger and more diverse cohorts.

\section*{Conclusion}
We presented \textbf{Fair-LoRA}, a unified LoRA-based framework for fairness-aware fine-tuning of medical VLMs. Across glaucoma (ethnicity) and cardiomegaly (race) benchmarks, we show that standard LoRA fine-tuning can substantially amplify subgroup disparities (up to 2.47$\times$), even as overall accuracy improves, reflecting that aggregate gains can be unevenly distributed across demographic groups. In contrast, \textbf{FR-LoRA} and \textbf{HF-LoRA} reduce subgroup accuracy gaps on both datasets, with HF-LoRA offering a strong accuracy--fairness trade-off. In particular, all Fair-LoRA variants retain the efficiency of PEFT by updating less than 0.5\% of the model parameters. For real-world applications, we recommend \textbf{HF-LoRA} when a balanced trade-off between overall performance and fairness is desired. When minimizing disparities is the primary objective, the best choice was dataset-dependent in our experiments (\textbf{GroupDRO-LoRA} on glaucoma and \textbf{FR-LoRA} on cardiomegaly). In settings with severe demographic imbalance, unconstrained fine-tuning should generally be avoided. Overall, Fair-LoRA demonstrates that meaningful fairness improvements in medical artificial intelligence need not require computationally prohibitive full-model adaptation, facilitating real-world adoption in resource-constrained clinical workflows.

\makeatletter
\renewcommand{\@biblabel}[1]{\hfill #1.}
\makeatother

\bibliographystyle{vancouver}
\bibliography{references}

\end{document}